\documentclass{easychair}

\usepackage{doc}
\usepackage{booktabs}
\usepackage{float} 
\usepackage{amsmath, amssymb}
\usepackage{subcaption}
\usepackage{makecell}

\title{InpaintTrace: An Object-Level Benchmark for Inpainting Localization Across Time}

\author{
Serafino Pandolfini\inst{1}\thanks{Corresponding author}
\and
Matteo Ferrara\inst{1}
\and
Lorenzo Pellegrini\inst{1}
\and
Davide Maltoni\inst{1}
\and
Marco Ramilli\inst{2}
\and
Daniele Bellavista\inst{2}
}

\institute{
University of Bologna, Italy\\
\email{serafino.pandolfini@unibo.it},
\email{matteo.ferrara@unibo.it},
\email{l.pellegrini@unibo.it},
\email{davide.maltoni@unibo.it}
\and
IdentifAI, Italy\\
\email{marco.ramilli@identifai.net},
\email{daniele.bellavista@identifai.net}
}

\authorrunning{S. Pandolfini, M. Ferrara, L. Pellegrini, D. Maltoni, M. Ramilli and D. Bellavista}

\titlerunning{}

\begin{document}

\maketitle

\begin{abstract}
Recent advances in generative inpainting have enabled increasingly realistic image manipulations, raising new challenges for image forensic detection and localization methods. However, existing benchmarks do not fully address the need for realistic, diverse, and systematically controlled inpainting scenarios, together with evaluation protocols that assess generalization to previously unseen generative models. To address these limitations, we introduce InpaintTrace, a benchmark comprising 24,000 object-level manipulations produced by six inpainting and image-editing models. Starting from real-world images, object-level masks are automatically extracted to construct realistic manipulation scenarios, while semantic categories and predefined mask-area intervals are used to promote dataset diversity and balance. The benchmark also introduces a temporal evaluation protocol that progressively incorporates generative models according to their release dates, enabling the assessment of localization performance on both previously encountered and unseen generators. Experiments with five publicly available localization checkpoints reveal limited generalization to generative manipulations, with pixel-level AUROC values ranging from 0.487 to 0.530. Fine-tuning on the proposed benchmark substantially improves localization performance, with SparseViT increasing its in-domain F1-score from 0.061 to 0.442 and pixel-level AUROC from 0.530 to 0.843. Robustness experiments show that Gaussian noise causes the largest performance drop among the individual image degradations tested. Across four external benchmarks, localization performance varied by generator and manipulation type. Across three BR-Gen test sets, SparseViT fine-tuned on InpaintTrace achieved a mean pixel-level IoU of 0.146. On TGIF2’s semantic-mask subsets, SparseViT achieved mean per-image F1-scores of 0.27 on fully regenerated FLUX.1 Dev images and 0.26 on Fill Dev images, exceeding the corresponding published original-checkpoint scores. The dataset and code are available at \href{https://github.com/MI-BioLab/InpaintTrace}{https://github.com/MI-BioLab/InpaintTrace}.
\end{abstract}

\section{Introduction}

Recent advances in generative models have substantially changed the nature of image manipulation. Operations that previously required explicit copy-move procedures, manual retouching, image splicing, or specialized editing skills can now be performed using generative models with limited user intervention. In particular, image inpainting has evolved from a primarily image-restoration oriented task, aimed at reconstructing missing or corrupted regions based on their surrounding context, into a powerful mechanism for localized semantic image editing. Early approaches such as LaMa~\cite{Suvorov2022LaMa} improved the reconstruction of large missing regions by using image-wide receptive fields based on Fourier convolutions, while transformer-based methods such as MAT~\cite{Li2022MAT} further improved the modeling of long-range dependencies in high-resolution inpainting. The subsequent adoption of diffusion models substantially increased the realism and semantic flexibility of generated content. Systems such as SDXL Inpainting~\cite{podell2024sdxlinpaint} and FLUX.1 Fill~\cite{flux2024} provide dedicated architectures for reconstructing masked regions, whereas approaches such as BrushNet~\cite{ju2024brushnet} introduce explicit conditioning mechanisms that incorporate the original image into the diffusion-based generation process. PowerPaint~\cite{zhuang2023powerpaint} further extends controllable inpainting through task-specific prompts that support context-aware filling, text-guided object synthesis, object removal, and shape-guided editing. These developments have transformed inpainting from a reconstruction technique into a practical mechanism for realistic and localized image manipulation.

More recently, generative image editing has increasingly shifted toward general-purpose models that unify image generation and instruction-guided editing. Unlike dedicated inpainting models, which explicitly formulate the task as the reconstruction of a predefined masked region, these models are designed to perform a broader range of image-to-image transformations, including object addition and removal, attribute modification, and localized content replacement. Models such as FLUX.1 Kontext~\cite{labs2025flux1kontextflowmatching}, Qwen-Image~\cite{wu2025qwenimagetechnicalreport}, LongCat-Image~\cite{meituanlongcatteam2025longcatimagetechnicalreport}, and FLUX.2 Klein~\cite{blackforestlabs2026flux2klein} demonstrate increasingly capable instruction-guided image editing while preserving the visual consistency of unmodified regions. This evolution is progressively blurring the distinction between inpainting and general-purpose image editing. Although these models are not necessarily trained as dedicated inpainting systems, they can perform localized generative reconstruction when the target region is explicitly specified and the editing instruction requires the surrounding content to remain unchanged. Consequently, contemporary localized image manipulation is increasingly characterized not by the use of a specific inpainting architecture, but by the ability of a generative model to modify selected image regions while preserving the remainder of the original content.

This evolution poses a significant challenge to image forensics. In contrast to fully synthetic image generation, localized inpainting preserves most of the original image and regenerates only a selected region. Consequently, global image-level traces may remain dominated by authentic content, whereas the manipulated region may contain subtle generative traces that are difficult to distinguish from naturally occurring image variations. The task is therefore not only to determine whether an image has been manipulated, but also to identify the spatial extent of the manipulation. This distinction is particularly important when the manipulated content corresponds to a semantically meaningful object, as the generated region must remain consistent with its surroundings in terms of appearance, geometry, illumination, and scene context. Reliable image manipulation localization (IML) consequently requires methods that can identify local manipulation traces despite the perceptual coherence of the resulting image.

Although recent datasets and benchmarks have begun to address these challenges, existing inpainting-manipulation benchmarks leave several aspects of localized manipulation insufficiently controlled. Available datasets differ substantially in their mask-generation strategies, semantic composition, manipulation extent, and choice of generative models. In particular, randomly sampled or weakly constrained masks do not necessarily correspond to semantically meaningful objects or realistic editing targets, whereas object-centric datasets may exhibit strong semantic biases. Moreover, the distribution of manipulated-region sizes is rarely treated as an explicit experimental factor, despite its direct influence on the amount of evidence available to a detector. Very small manipulations may contain only limited detectable evidence, whereas larger manipulated regions may be considerably easier to identify. A benchmark designed to evaluate inpainting detection and localization should therefore explicitly control these factors rather than treating them as incidental properties of the data.

In this work, we address these limitations by introducing InpaintTrace, a benchmark of realistic object-level inpainting manipulations. The benchmark is constructed from real images collected from multiple publicly available datasets and organized into ten semantic categories. Semantically meaningful object regions are automatically extracted and manipulated using six contemporary generative models, including both dedicated inpainting models and general-purpose image-editing models. The dataset is balanced across predefined mask-area intervals, with particular emphasis on localized manipulations that occupy only a small fraction of the image. By combining diverse real-world content, object-level semantic structure, controlled manipulation sizes, and different generation paradigms, the proposed benchmark provides a challenging and systematically controlled setting for evaluating the detection and localization of AI-generated localized image manipulations.

The main contributions of this work are as follows:
\begin{enumerate}
\item We introduce a dataset of 24,000 object-level manipulations derived from 1,000 source images across ten semantic categories. The dataset provides pixel-level masks and uses predefined mask-area intervals to guide sampling. Its six generators include dedicated inpainting models and general-purpose image editors.
 \item We define a chronological benchmark that evaluates localization on previously encountered generators, on the next generator, and on their combined outputs. The protocol specifies common evaluation transformations and supports both cumulative training and incremental fine-tuning.
 \item We evaluate five publicly available IML checkpoints on the proposed test set and assess the best model trained on our dataset across four external benchmarks and a range of image degradations. The released checkpoints yield pixel-level AUROCs close to chance on our test set while training models on our dataset improves their in-domain localization, and the external comparisons show that the relative performance depends on how the manipulated image is constructed.
\end{enumerate}

The remainder of this paper is organized as follows. Section~\ref{sec:StateOfTheArt} reviews existing image manipulation datasets, generative inpainting benchmarks, and IML methods. Section~\ref{sec:DatasetAndBenchmark} details the creation of the proposed dataset and benchmark. Section~\ref{sec:ExperimentalEvaluation} presents the baseline evaluation, training on the proposed dataset, cross-dataset comparisons, and robustness experiments. Finally, Section~\ref{sec:FutureWork} concludes the paper and outlines directions for future research.

\section{State of the Art}\label{sec:StateOfTheArt}

Historically, IML research has relied on benchmarks designed primarily for conventional image manipulations, particularly splicing, which involves inserting content from one or more source images into a target image, and copy-move, which consists of copying a region within an image and pasting it elsewhere in the same image. CASIA v1.0 and v2.0~\cite{dong2013casia} have become widely used evaluation datasets, with v1.0 focusing primarily on splicing and the larger v2.0 covering both splicing and copy-move manipulations. COVERAGE~\cite{wen2016coverage} was specifically designed to evaluate copy-move manipulation localization by including visually similar but authentic objects, thereby addressing the ambiguity caused by natural image self-similarity. DEFACTO~\cite{mahfoudi2019defacto} further increased the scale and diversity of available data by introducing a large collection of automatically generated manipulations based primarily on MS-COCO~\cite{lin2015microsoftcococommonobjects}. Its general image-manipulation categories comprise approximately 19,000 copy-move, 105,000 splicing, and 25,000 object-removal manipulations, each accompanied by annotations that support manipulation localization. In particular, in the object-removal category, masked regions are reconstructed using a classical exemplar-based inpainting algorithm, which selects
and transfers patches from the surrounding image, rather than using a learned generative model. These datasets remain widely used in IML research. However, they were primarily designed around conventional manipulation processes and do not specifically address the forensic challenges posed by diffusion-based inpainting and generative image editing.

As summarized in Table~\ref{tab:dataset_comparison}, more recent benchmarks have begun to explicitly address the forensic challenges introduced by generative inpainting. Beyond the Brush (BtB) \cite{bertazzini2024beyond} proposes a fully automated pipeline for generating realistic inpainted images, combining segmentation-based mask extraction, large-language-model-generated editing prompts, and the Fooocus diffusion-based inpainting framework. The resulting dataset contains 22,167 manipulated images derived from 500 source images with the manipulated regions categorized according to their area relative to the original image: small regions cover up to 15\% of the image, medium regions cover 15–30\%, and large regions cover 30–60\%. GIM~\cite{chen2025gim}, in turn, introduces a million-scale benchmark containing 1.14 million authentic images and 1.14 million manipulated images. It uses an automated generation pipeline integrating SAM~\cite{kirillov2023segment} for manipulation mask extraction and an LLM for generating semantic replacement prompts. These datasets represent important steps toward evaluating IML methods on locally manipulated images produced by modern generative techniques. 

\begin{table*}[t]
\centering
\caption{Comparison of conventional and generative image
manipulation datasets.}
\label{tab:dataset_comparison}
\footnotesize
\setlength{\tabcolsep}{4pt}
\begin{tabular}{@{}lrrlr@{}}
\hline
\textbf{Dataset} &
\textbf{Real} &
\textbf{Manipulated} &
\makecell{\textbf{Manipulation}\\\textbf{Type}} &
\makecell{\textbf{\# Generative}\\\textbf{Models}} \\
\hline
CASIA v1.0 (2013)       \cite{dong2013casia}        & 800       & 921       & Splicing                          & 0 \\
CASIA v2.0 (2013)       \cite{dong2013casia}        & 7,491     & 5,123     & Copy-move, Splicing               & 0 \\
COVERAGE (2016)         \cite{wen2016coverage}      & 100       & 100       & Copy-move                         & 0 \\
DEFACTO (2019)          \cite{mahfoudi2019defacto}  & --        & 149,000   & Copy-move, Splicing, Inpainting   & 0 \\
DMID (2024)             \cite{LEE2024dmid}          & 2,479     & 29,745    & Inpainting                        & 4 \\
TGIF (2024)             \cite{mareen2024tgif}       & 3,124     & 74,976    & Inpainting, Splicing              & 3 \\
Beyond the Brush (2024) \cite{bertazzini2024beyond} & 500       & 22,167    & Inpainting                        & 1 \\
GIM (2025)              \cite{chen2025gim}          & 1,140,000 & 1,140,000 & Inpainting                        & 3 \\
SAGI-D (2025)           \cite{giakoumoglou2025sagi} & 77,900    & 95,839    & Inpainting                        & 8 \\
BR-Gen (2026)           \cite{cai2025brgen}         & 15,000    & 150,000   & Inpainting                        & 5 \\
TGIF2 (2026)            \cite{mareen2026tgif2}      & 3,124     & 271,788   & Inpainting, Splicing              & 6 \\
\hline
\textbf{Ours}                                       & 1,000     & 24,000    & Inpainting, Editing               & 6 \\
\hline
\end{tabular}
\end{table*}

Other studies have focused specifically on the forensic characteristics of text-guided and diffusion-based inpainting. The Diffusion Model Inpainting Dataset (DMID)~\cite{LEE2024dmid} provides a benchmark of diffusion-generated inpaintings created using multiple diffusion models and mask types. The accompanying study also introduces a localization method based on the inter- and intra-region similarity of frequency features. Its results highlight the potential of frequency-domain relationships for identifying manipulated regions, thereby complementing methods that primarily rely on conventional image-level forensic features. TGIF~\cite{mareen2024tgif} introduced a benchmark containing approximately 75,000 manipulated images generated using Stable Diffusion 2~\cite{rombach2021highresolution}, SDXL~\cite{podell2024sdxlinpaint}, and Adobe Firefly~\cite{AdobeFirefly2026}, explicitly targeting IML and synthetic image detection (SID). Its experiments exposed an important limitation of existing approaches: conventional localization methods evaluated on this dataset can identify manipulated regions when the generated content is spliced into the original image, but struggle when the entire image is regenerated after inpainting. Conversely, image-level synthetic image detectors can recognize such images as synthetic but cannot localize the manipulated region. TGIF therefore established that the distinction between localized splicing and fully regenerated content is fundamental to the evaluation of  methods for generative inpainting.

Subsequent efforts have further improved the semantic coherence and perceptual realism of the generated manipulations included in benchmarks and datasets. SAGI~\cite{giakoumoglou2025sagi} introduces a model-agnostic pipeline that combines semantic alignment with uncertainty-guided assessment to produce more realistic inpainting results. Its associated SAGI-D dataset contains 95,839 inpainted images derived from 77,900 original images, together with their corresponding masks and prompts, thus providing a diverse resource for training and evaluating IML methods. More recent benchmarks have expanded both the range of manipulation targets and the diversity of generation pipelines. BR-Gen~\cite{cai2025brgen} introduces 150,000 locally manipulated images through an automated pipeline and moves beyond object-level manipulation by considering scene regions such as the background, sky, and ground. This broader formulation reflects the fact that realistic image editing is not restricted to isolated objects. TGIF2~\cite{mareen2026tgif2} extends TGIF with 196,812 additional manipulated images, bringing the combined total to 271,788 images generated by six models. Its evaluation shows that both localization and synthetic image detection methods exhibit degraded performance on newer FLUX.1-generated manipulations and that fine-tuning can introduce an object bias into localization models. The same study also shows that generative super-resolution can substantially weaken manipulation traces. Together, these findings indicate that benchmark design has itself become a critical factor in evaluating the robustness and generalization of IML models.

Alongside the development of increasingly realistic benchmarks, image manipulation localization methods have evolved from relying primarily on low-level forensic artifacts to combining forensic, semantic and structural information. TruFor~\cite{guillaro2023Trufor}, for example, combines RGB information with a learned noise-sensitive fingerprint through a transformer-based fusion architecture, producing both pixel-level localization maps and image-level integrity estimates. More recent approaches explicitly address the difficulty of separating manipulation-related evidence from image semantics. SparseViT~\cite{su2025sparsevit} uses sparse attention to suppress semantic interactions and encourage the extraction of manipulation-sensitive, non-semantic features. HIDE~\cite{ji2026hide} combines frequency-domain representations with high-level semantic features extracted from the intermediate layers of a latent diffusion model and integrates these complementary cues into a segmentation network. By contrast, Mesorch~\cite{zhu2025mesorch} jointly models microscopic manipulation traces and macroscopic semantic information through a multi-scale hybrid CNN-Transformer architecture. These approaches reflect a broader shift from purely artifact-driven localization toward representations that account for both the visual context in which a manipulation occurs and the subtle traces introduced by the manipulation itself.

\section{Dataset and Benchmark Protocol}\label{sec:DatasetAndBenchmark}

To build InpaintTrace, we collected real-world images from four publicly available datasets: LAION-400M~\cite{schuhmann2021laion400mopendatasetclipfiltered}, Open Images V7~\cite{OpenImages}, RAISE~\cite{dang2015raise}, and Unsplash Lite~\cite{unsplashlite}.

Unlike inpainting datasets based on randomly generated masks, our objective is to construct realistic object-level manipulation scenarios in which inpainting is used to remove, replace, or modify specific elements within an image. To this end, masks are automatically extracted from objects in real images and used to define the regions to be manipulated. This process produces authentic image-mask pairs in which each target region corresponds to a meaningful visual object embedded in its original scene context, while controlling the distribution of mask sizes and semantic categories.

The dataset construction pipeline consists of two main stages. In the first stage, real source images are filtered, categorized, and processed to extract object-level masks and create a balanced collection of authentic image-mask pairs. In the second stage, these pairs are provided as input to six generative models to generate synthetic inpainted images, yielding the final set of manipulated samples used for evaluation.

\subsection{Image Collection and Pre-processing}

\begin{figure}[h]
\centering
\includegraphics[width=1\linewidth]{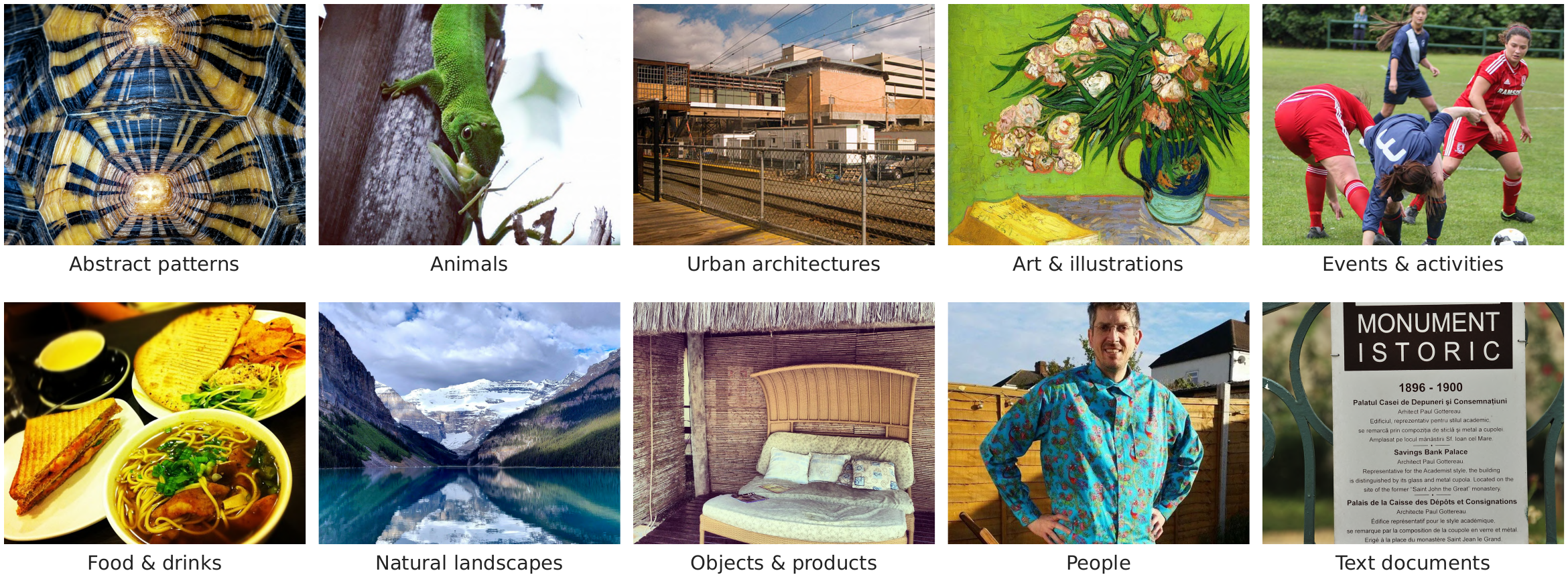}
\caption{Representative examples from the ten semantic categories used to ensure semantic diversity and balance within the dataset.}
\label{fig:semantic_categories}
\end{figure}

The initial image pool was subjected to a quality-filtering stage. Images were discarded if they were corrupted, had insufficient spatial resolution, exhibited excessively elongated aspect ratios, were grayscale, or showed excessive blurring. To exclude low-resolution images, the resolution filter retained only images with both dimensions measuring at least 1024 pixels.

To ensure that the dataset covers a diverse and balanced range of scenes and subjects, the original images were divided into ten coarse semantic categories according to their content. This categorization served as a stratification criterion during dataset construction, preventing the final dataset from being dominated by a limited number of visual subjects or scene types.

The categories were automatically assigned based on CLIP~\cite{radford2021clip} image-text similarity and included abstract patterns, animals, urban architecture, art and illustrations, events and activities, food and drinks, natural landscapes, objects and products, people, and text documents (Figure \ref{fig:semantic_categories}). Images with ambiguous semantic assignments were discarded based on the confidence margin between the highest-scoring category and the remaining categories. Finally, perceptual hashing was used to remove near-duplicate images within each semantic category.

All retained images were resized such that their shortest side measured exactly 1024 pixels. This normalization preserves the original aspect ratio while allowing a meaningful $1024 \times 1024$ crop to be subsequently extracted from each image. Unlike direct resizing to a square resolution, this approach avoids geometric distortions and preserves the natural appearance of objects and scenes. 


\subsection{Object Mask and Crop Extraction}

\begin{figure}[t]
\centering
\includegraphics[width=1\linewidth]{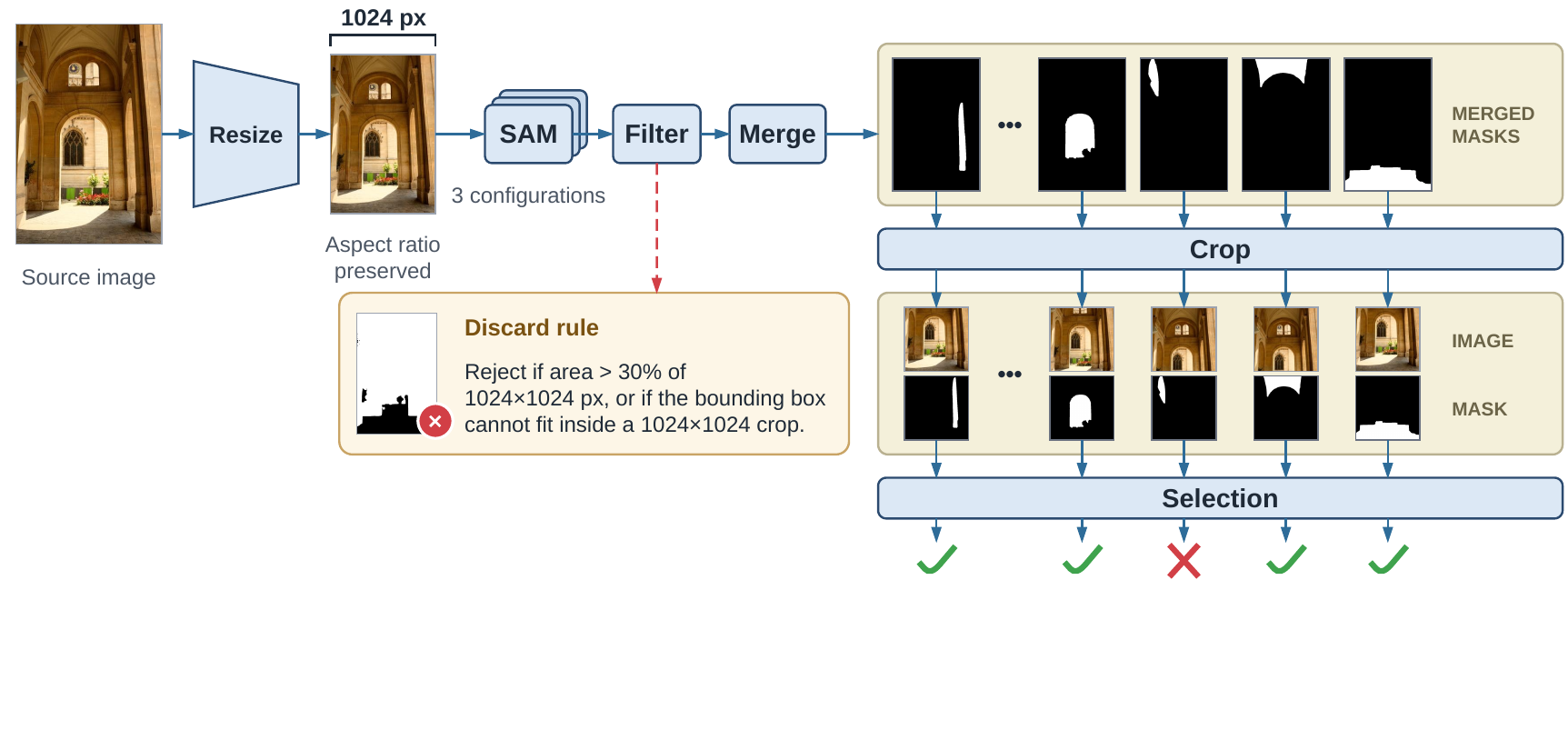}
\caption{Overview of the pipeline for automatic object-mask extraction and object-centered crop generation and selection.}
\label{fig:workflow}
\end{figure}

To construct realistic object-level inpainting examples, object masks were automatically extracted from the source images and used to generate crops containing both the target object and its surrounding scene context. The overall procedure is illustrated in Figure~\ref{fig:workflow}.

Object masks were automatically generated using the Segment Anything Model (SAM)~\cite{kirillov2023segment}. To increase the diversity of object proposals, three SAM configurations with different sampling densities and confidence thresholds were applied independently to each image, allowing the detection of objects of different sizes.

SAM can produce multiple highly overlapping mask proposals for the same object, often with slightly different boundaries. Treating these proposals as separate regions would introduce redundant manipulation targets and could result in the same object or region being selected multiple times. To reduce this redundancy, the resulting masks were merged using a containment-based post-processing procedure. 

The resulting masks were sorted in ascending order according to their area, and the merging process started from the smallest masks. For each pair of overlapping masks, if at least 90\% of the smaller mask was contained within the larger one, the two proposals were considered to represent the same object and were merged by taking their union. This operation consolidated redundant proposals while retaining their combined spatial extent. The procedure was first applied independently to the masks generated by each SAM configuration and was then repeated on the combined set of masks obtained from all three configurations. This two-stage merging process reduced duplicate object proposals both within individual configurations and across different configurations, while preserving meaningful object boundaries.

Before mask merging, all masks generated by SAM were subjected to two filtering criteria. First, masks whose area exceeded 30\% of a fixed reference area of $1024 \times 1024$ pixels were discarded. Second, masks whose spatial extent could not be fully enclosed within a $1024 \times 1024$ crop were also discarded. The area threshold was motivated by our previous study~\cite{pandolfini2026detectinglocalizeddeepfakessynthetic}, which showed that, under the experimental conditions considered, state-of-the-art deepfake detectors could reliably identify inpainting manipulations when the manipulated region occupied more than approximately 30\% of an image, even without having been specifically trained on inpainted images. We therefore focused on smaller, more localized regions, which provide a more challenging setting for detection and localization experiments. The latter criterion was assessed based on the dimensions of the mask's bounding box, ensuring that each retained mask could, in principle, be entirely contained within a crop of the target resolution.  

During mask merging, each proposed union was required to satisfy the same area constraint, preventing the creation of excessively large merged regions. 

After the final mask merging and area filtering, the remaining binary masks were dilated using a $3 \times 3$ square structuring element for three iterations. This dilation reduced the likelihood that residual pixels or boundary artifacts from the original object would remain immediately adjacent to the inpainted region while approximately preserving the overall shape of the object. This operation represents the final step of the mask-processing procedure.

For each valid object mask, a corresponding $1024 \times 1024$ crop was then extracted from both the image and the mask. This resolution was selected because power-of-two spatial dimensions are commonly adopted in CNN-based vision architectures and because it is supported by all the inpainting and editing models considered in our experiments, while also enabling high-quality image generation. The crop-selection procedure was constrained to ensure that the entire mask remained within the crop boundaries. Whenever possible, a safety margin was maintained between the mask boundary and the crop border to prevent objects from being artificially truncated.

The resulting procedure produced inpainting examples in which the manipulated region is fully visible while sufficient contextual information from the surrounding scene is preserved. Samples for which no valid crop satisfying these constraints could be identified were discarded.

\subsection{Mask Area Distribution and Dataset Balancing}

Since the size of the manipulated region may influence the difficulty of detection and localization, mask area was considered a key criterion in the dataset balancing procedure. The extracted masks were therefore grouped according to their area relative to the complete $1024 \times 1024$ crop. 

Masks covering less than 1\% of the crop area were discarded because extremely small regions provide limited spatial evidence for evaluating generative reconstruction. Masks covering more than 30\% of the final crop area were also excluded, consistently with the area constraint introduced in the previous subsection. The remaining masks were divided into five area intervals: [1\%,6\%[, [6\%,12\%[, [12\%,18\%[, [18\%,24\%[ and [24\%,30\%[.

\begin{figure}[htbp]
    \centering
    \includegraphics[width=1\linewidth]{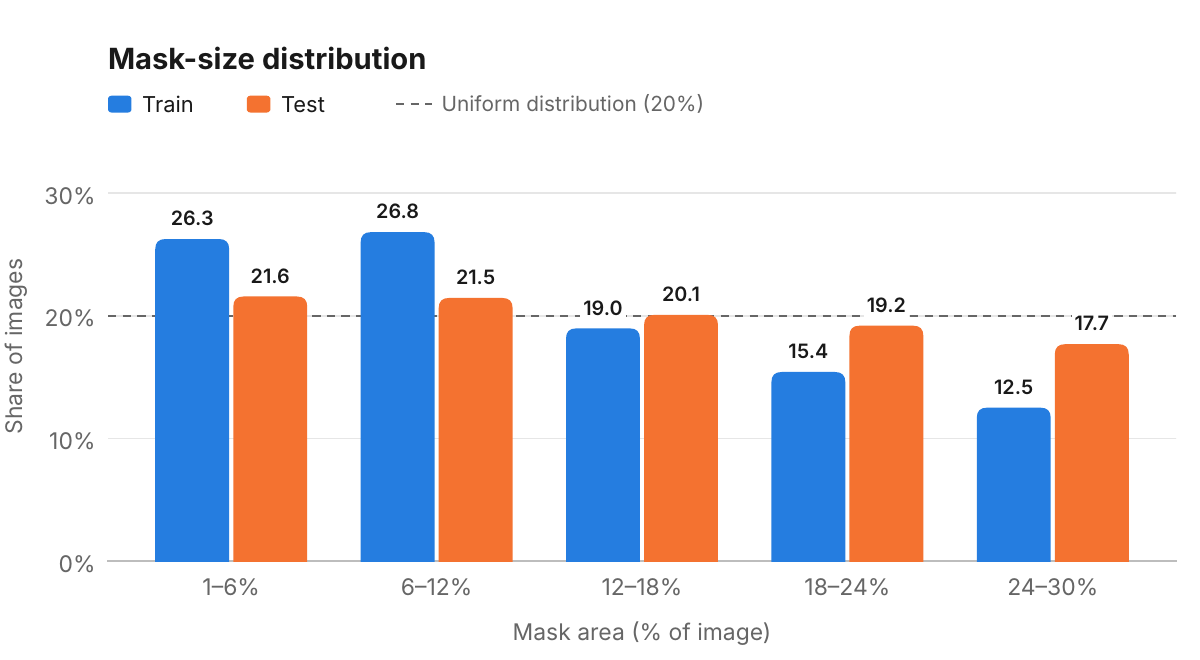}
    \caption{Distribution of the masks in bins for the training and test sets.}
    \label{fig:mask_distribution}
\end{figure}

Candidate images were selected independently within each semantic category, with the training and test sets balanced separately across the five mask-area intervals. The selection process was performed sequentially, prioritizing the test set: images were first selected to achieve a balanced distribution across its mask-area intervals, followed by the selection of training images. Because most automatically extracted masks fell within the smaller area intervals, the selection procedure prioritized images containing larger masks within each interval to achieve a more balanced representation of the different manipulation sizes, as shown in Figure~\ref{fig:mask_distribution}.

For each selected source image, four distinct masks were selected whenever available. Selecting multiple masks from the same image increased the diversity of inpainting scenarios while preserving a common scene context. When fewer than four distinct masks were available, existing masks were reused with different valid crop positions whenever possible.

For each of the ten semantic categories, 100 source images were selected, of which 80 were assigned to the training set and 20 to the test set. All crops derived from the same source image were assigned to the same set, preventing samples with nearly identical contextual information from appearing in both the training and test sets and thereby reducing the risk of information leakage.

Overall, the 1,000 selected source images yielded 4,000 image-mask pairs, comprising 3,200 training samples and 800 test samples. Table~\ref{tab:source_datasets} reports their distribution across the four source datasets, distinguishing between the number of original source images and the number of resulting image-mask pairs.

\begin{table}
\centering
\caption{Distribution of original source images and authentic image-mask pairs across the four source datasets. Each original source image contributes four image-mask pairs. The train and test counts refer to image-mask pairs rather than distinct source images.}
\label{tab:source_datasets}
\small
\begin{tabular}{lrrrrr}
\toprule
\textbf{Source Dataset} & \textbf{Source Images} & \textbf{Train Pairs} & \textbf{Test Pairs} & \textbf{Total Pairs} & \textbf{\% of Pairs} \\
\midrule
LAION-400M & 251 & 804 & 200 & 1,004 & 25.1\% \\
Open Images V7 & 280 & 916 & 204 & 1,120 & 28.0\% \\
RAISE & 82 & 260 & 68 & 328 & 8.2\% \\
Unsplash Lite & 387 & 1,220 & 328 & 1,548 & 38.7\% \\
\midrule
\textbf{Total} & \textbf{1,000} & \textbf{3,200} & \textbf{800} & \textbf{4,000} & \textbf{100.0\%} \\
\bottomrule
\end{tabular}
\end{table} 

\subsection{Image Generation}

\begin{figure}[t]
\centering
\includegraphics[width=1\linewidth]{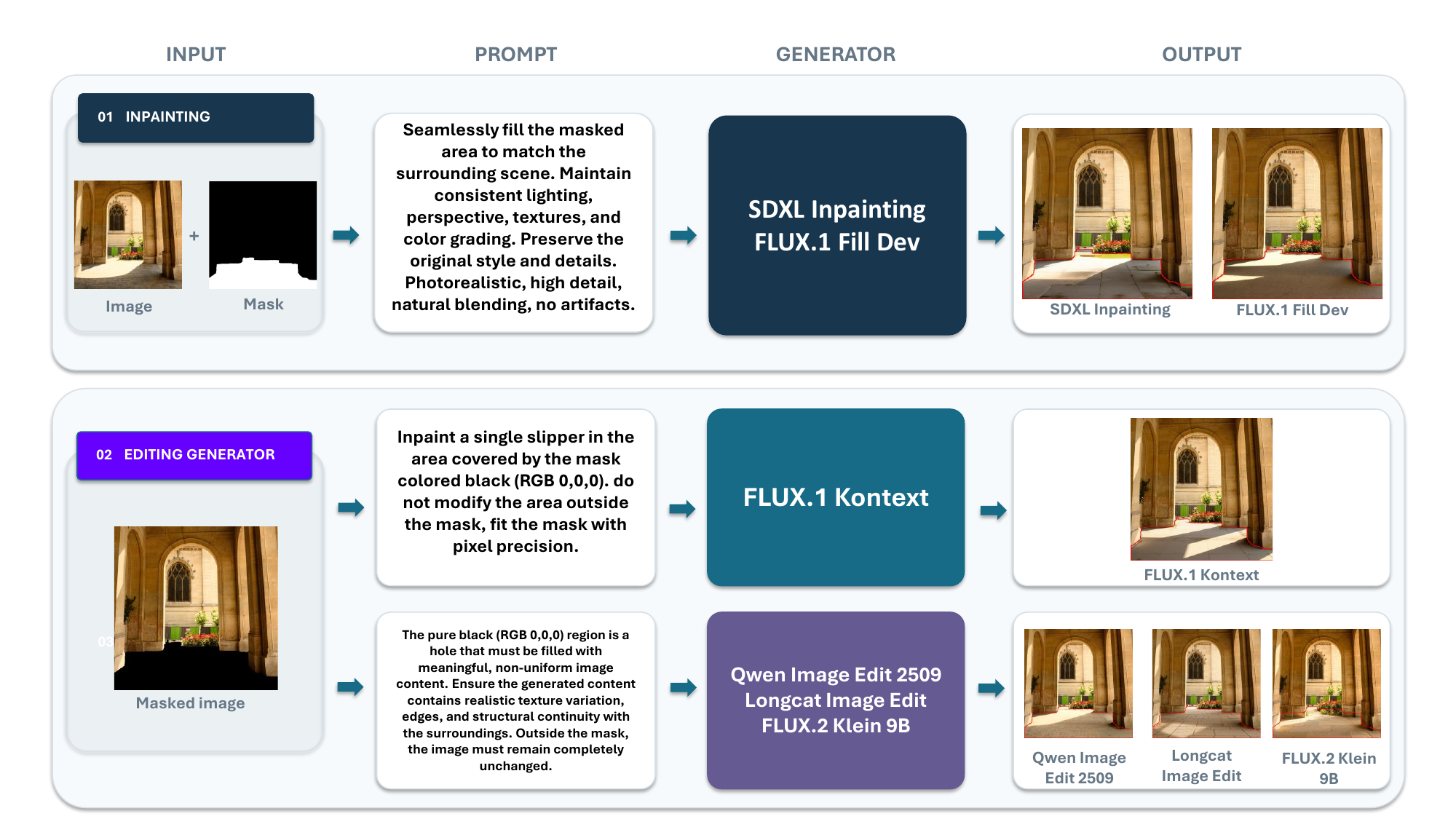}
\caption{Overview of the three pipelines used to generate the inpainted images.}
\label{fig:generation}
\end{figure}

Starting from the authentic image-mask pairs described in the previous section, inpainted images were produced using six generative models. For each image-mask pair, one output was selected from each model, as illustrated in Figure~\ref{fig:generation}. The resulting dataset therefore comprised 24,000 manipulated images, corresponding to six versions of each of the 4,000 authentic image-mask pairs.

Two of the selected models, SDXL Inpainting~\cite{podell2024sdxlinpaint} and FLUX.1 Fill Dev~\cite{flux2024}, are specifically designed for image inpainting. Both models follow the standard inpainting formulation, using the original image as visual context and the corresponding binary mask to identify the region to be reconstructed. Since the objective is to reconstruct the missing region from the surrounding visual context rather than introduce user-specified content, both models were given the same generic prompt, encouraging realistic reconstruction while preserving consistency with the original scene.

The remaining four models, FLUX.1 Kontext Dev~\cite{labs2025flux1kontextflowmatching}, Qwen-Image-Edit-2509~\cite{wu2025qwenimagetechnicalreport}, LongCat-Image-Edit~\cite{meituanlongcatteam2025longcatimagetechnicalreport}, and FLUX.2 Klein 9B~\cite{blackforestlabs2026flux2klein}, are general-purpose image-editing models. In the configuration adopted in this study, these models were not provided with a binary mask as an explicit conditioning input. Instead, they received a masked version of the image, in which the pixels within the target region were replaced with a uniform color. The editing prompts explicitly instructed the models to interpret this region as missing content to be reconstructed while preserving the appearance and structure of the remainder of the image.

For each general-purpose editing model, approximately 25 different prompt formulations were evaluated to encourage faithful inpainting behavior. These formulations differed primarily in the level of detail used to describe the missing region and in how explicitly they constrained modifications outside the target region. For each model, the same set of formulations was consistently applied to all input images. FLUX.1 Kontext Dev was an exception: because of its more limited prompt-context capability, it required a separate and more concise set of formulations that nevertheless retained the same essential instructions. One candidate was generated for each prompt formulation and input image-mask pair, resulting in approximately 25 candidate images for each combination of input image and general-purpose editing model.

Candidate selection was performed independently for each image-mask pair and model using Unmasked-Region Mean Absolute Error (UR-MAE), a pixel-wise measure of the average RGB discrepancy between the authentic and generated images over the unmasked region, alongside visual inspection. Rather than systematically selecting the candidate with the lowest UR-MAE in the unmasked region, the procedure balanced preservation of the original content outside the target region against the realism and semantic consistency of the reconstruction within it. This trade-off was assessed on a sample-by-sample basis, taking into account the semantic content of the image and the size of the manipulated region. The selected candidate was therefore the one providing the best overall compromise between unmasked-region preservation and inpainting quality. The entire selection procedure was completed during dataset construction, before any localization experiments were performed on the test set. Candidate selection was therefore not influenced by the performance of the localization methods subsequently evaluated in this work.

\begin{figure}[t]
\centering
\includegraphics[width=1\linewidth]{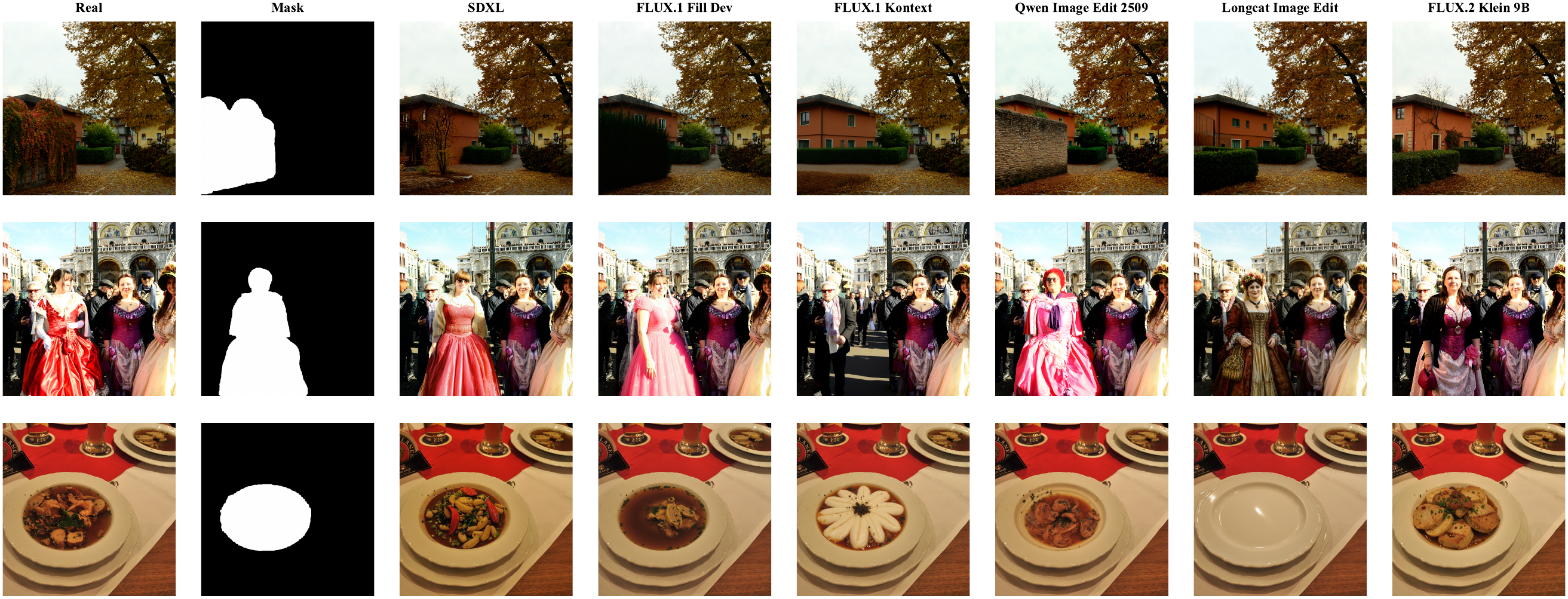}
\caption{Random samples from the dataset showing real images, their respective masks and the inpainted images produced by the different models used.}
\label{fig:image_samples}
\end{figure}

Figure~\ref{fig:image_samples} presents representative examples from the resulting dataset, showing the authentic images, their corresponding binary masks, and the selected inpainting outputs produced by the six generative models. The examples illustrate the different reconstruction behaviors across models, as well as their ability to preserve the content outside the target region.

To quantify how faithfully each generated image preserves the original scene outside the target region, we computed an automatic preservation metric based on the pixel-wise difference between the generated and authentic images. Given an authentic image $I$, its generated counterpart $\hat{I}$, and a binary mask $M$, the metric is defined as:

\[
\text{UR-MAE}(I,\hat{I},M)=
\frac{1}{|\Omega|}
\sum_{p\in\Omega}
\frac{1}{3}
\sum_{c\in\{R,G,B\}}
\left|
I_c(p)-\hat{I}_c(p)
\right|,    
\]

where

\[
\Omega=\{p \mid M(p)=0\}
\]

denotes the set of pixels outside the target inpainting region, and $|\Omega|$ its cardinality. For each $p$, $I_c(p)$ and $\hat{I}_c(p)$ represent the intensity values of color channel $c$ in the authentic and generated images, respectively. RGB intensities are represented in the range $[0,255]$. Lower UR-MAE values indicate better preservation of the unmasked content,  with zero corresponding to an exact match. However, the metric does not assess the realism or semantic consistency of the content synthesized within the mask.

The metric served as a quantitative reference for assessing unmasked-region preservation, while visual inspection was used to evaluate reconstruction quality within the masked region and identify failures not captured by the metric. Candidate selection therefore did not rely exclusively on the lowest UR-MAE.

Table~\ref{tab:unmasked_error} shows that general-purpose image-editing models can preserve the unmasked region as effectively as, and in some cases better than, dedicated inpainting models. Qwen-Image-Edit-2509 and FLUX.1 Kontext Dev achieve the two lowest mean errors, at 4.3 and 4.5, respectively, outperforming both dedicated inpainting models. A substantial difference is also observed between the two dedicated models: FLUX.1 Fill Dev achieves a mean error of 5.4, compared with 7.5 for SDXL Inpainting. FLUX.2 Klein 9B obtains an intermediate value of 5.8, higher than that of FLUX.1 Fill Dev but lower than that of SDXL Inpainting. Overall, three of the four general-purpose editing models outperform SDXL Inpainting, while two outperform both dedicated models according to this metric. These results indicate that effective preservation of unmasked content does not require explicit support for mask-conditioned inpainting.

\begin{table}[H]
    \centering
    \caption{
        Unmasked-Region Mean Absolute Error (UR-MAE) for the six generative models evaluated on the final dataset.
        The column $j$ identifies the chronological window ($w_j$) in which each model is introduced.
        The table reports the mean and standard deviation of the per-image scores, with lower mean values indicating better preservation of the original content outside the target region. Release dates refer to the public release of the evaluated model or checkpoint.
    }
    \label{tab:unmasked_error}
    \small
    \begin{tabular}{ccccrr}
    \toprule
    $j$ & \textbf{Model} & \textbf{Type} & \textbf{Release}
        & \multicolumn{2}{c}{\textbf{UR-MAE}} \\
    \cmidrule(lr){5-6}
        & & & & \textbf{Mean} & \textbf{Std} \\
    \midrule
        0 & SDXL Inpainting \cite{podell2024sdxlinpaint}
          & Inpainting & Sep.\ 2023 & 7.5 & 3.7 \\
        1 & FLUX.1 Fill Dev \cite{flux2024}
          & Inpainting & Nov.\ 2024 & 5.4 & 2.3 \\
        2 & FLUX.1 Kontext Dev \cite{labs2025flux1kontextflowmatching}
          & Editing & Jun.\ 2025 & 4.5 & 2.6 \\
        3 & Qwen-Image-Edit-2509 \cite{wu2025qwenimagetechnicalreport}
          & Editing & Sep.\ 2025 & 4.3 & 3.6 \\
        4 & LongCat-Image-Edit \cite{meituanlongcatteam2025longcatimagetechnicalreport}
          & Editing & Dec.\ 2025 & 11.3 & 4.9 \\
        5 & FLUX.2 Klein 9B \cite{blackforestlabs2026flux2klein}
          & Editing & Jan.\ 2026 & 5.8 & 2.6 \\
        \bottomrule
    \end{tabular}
\end{table}

In contrast, LongCat-Image-Edit exhibits markedly different behavior, with a mean error of 11.3, as well as the highest standard deviation, at 4.9. These values indicate both poorer preservation and greater variability across samples. Under the conditioning and prompting strategy adopted in this study, LongCat-Image-Edit therefore appears less effective and less consistent in preserving the original content outside the masked region.

Taken together, these findings support the feasibility of using general-purpose image-editing models to construct inpainted datasets without restricting the generation process to models specifically trained for inpainting. However, the substantial differences among the evaluated editing models indicate that this capability is model-dependent rather than an inherent property of general-purpose image-editing systems. Because the metric considers only the unmasked region, these results must be interpreted alongside the visual assessment of reconstruction quality within the mask.

\subsection{Benchmark Protocol}

The proposed benchmark evaluates the ability of IML methods to identify generative manipulations produced by both known and previously unseen inpainting and image-editing models. Inspired by the temporal evaluation strategy introduced in AI-GenBench~\cite{pellegrini2025aigenbench}, it adopts a chronological framework in which generative models are progressively introduced according to their release dates. However, unlike AI-GenBench, which groups multiple generators within each temporal window, our benchmark considers a single generator per window because of the more limited number of available models compared with the image generators considered in AI-GenBench.

\subsubsection{Temporal Benchmark Organization}

The six generative models are ordered chronologically according to their public release dates, reported in Table~\ref{tab:unmasked_error}, and assigned to six consecutive temporal windows, denoted by $w_j$, with $j \in \{0,\ldots,5\}$.

At training stage $k$, the training set includes samples from the generator introduced in window $w_k$. Depending on the training strategy adopted, it may also include samples from the generators introduced in earlier windows $w_0,\ldots,w_{k-1}$.

In each window, the checkpoint can be evaluated on the following subsets of the test partition. Each includes authentic images alongside the manipulations from the indicated windows.

\begin{itemize}
    \item \textbf{Past Period:} the evaluation set includes authentic images and manipulated images produced by the generators associated with windows $w_j$, with $j \leq k$. This setting evaluates the model's ability to localize manipulations produced by generators encountered during training.

    \item \textbf{Next Period:} the evaluation set includes authentic images and manipulated images produced by the generator associated with window $w_{k+1}$. This setting evaluates the model's ability to generalize to an unseen generator, simulating the introduction of a new inpainting or image-editing model in the near future.

    \item \textbf{Whole Period:} the evaluation set includes authentic images and manipulated images produced by the generators associated with windows $w_j$, with $j \leq k+1$. This setting evaluates the model's overall localization performance on a combined set of manipulations from generators encountered during training and from the unseen generator in the next window, when available.
\end{itemize}

Next Period and Whole Period evaluations are performed whenever a subsequent window is available, whereas Past Period evaluation can be performed at every training step. All three settings use samples from the same underlying test partition, ensuring a consistent evaluation across training stages. 

\subsubsection{Data Composition and Sampling}

All authentic images are included in every temporal window during both training and evaluation, allowing the localization methods to distinguish manipulated content from authentic image regions. For each generator, authentic samples were replicated separately in the training and test partitions to match the corresponding numbers of manipulated images. In each window, the training strategy determines which generators contribute to the training set, and the evaluation protocol determines which generators contribute to the evaluation set. Each replicated entry is processed separately by the applicable augmentation pipeline. All authentic and manipulated crops from the same source image belong to the same partition.

For training, an augmentation multiplier of $am$ is applicable to both authentic and manipulated samples after class balancing. Each sample in the balanced training set is presented $am$ times per epoch, with independently sampled augmentations for each occurrence. This procedure increases the diversity of the training inputs while preserving the correspondence between manipulated images and their ground-truth masks in the balanced training set.

For evaluation, each sample in the balanced test set is evaluated only once using the deterministic preprocessing and image transformations described in the following subsection.

\subsubsection{Image Preprocessing and Augmentation}

All images in the dataset have an initial resolution of $1024 \times 1024$ pixels. The benchmark defines separate augmentation pipelines for training and evaluation. A method may customize its training pipeline, while the benchmark defines the evaluation transformations and their parameters. Each transformation in the evaluation pipeline is seeded to make the transformations reproducible under the same evaluation setup.

Table~\ref{tab:augmentation} lists the evaluation transformations in the order in which they are applied. Random resizing uses a single scale factor for both spatial dimensions, preserving the aspect ratio up to pixel rounding. The image and its ground-truth mask are resized together, using nearest-neighbor interpolation for the mask to preserve its labels. Grayscale conversion, JPEG compression, and Gaussian noise are applied only to the image.

\begin{table}[h]
\centering
\caption{Evaluation augmentation pipeline. Probabilities refer to the application of each transformation. Joint transformations are applied consistently to images and their corresponding masks.}
\label{tab:augmentation}
\small
\begin{tabular}{llcc}
\toprule
\textbf{Order} & \textbf{Transformation} &
\textbf{Probability} & \textbf{Application} \\
\midrule

1 & Grayscale conversion & 0.1 & Image only \\
2 & JPEG compression (quality 50--100) & 0.5 & Image only \\
3 & Gaussian noise & 0.3 & Image only \\
4 & JPEG compression (quality 50--100) & 0.2 & Image only \\
5 & Random resizing (scale $[0.5, 1.5]$) & 1.0 & Image and mask \\
6 & JPEG compression (quality 50--100) & 0.1 & Image only \\
\bottomrule
\end{tabular}
\end{table}

Inspired by AI-GenBench~\cite{pellegrini2025aigenbench}, the evaluation pipeline uses moderate transformations to approximate the processing that images undergo on social media and messaging platforms while preserving visual quality. For localization, the pipeline retains the full image frame and resizes the image and its mask by the same scale factor, preserving the fraction of the image covered by the inpainted region.

\subsubsection{Evaluation Metrics}

The benchmark supports both image-level classification and pixel-level localization, allowing methods to be evaluated according to their ability to identify manipulated images and spatially locate the corresponding generated regions.

For image-level classification, the Area Under the Receiver Operating Characteristic Curve (AUROC) is adopted as the primary evaluation metric. It measures the ability of a method to distinguish authentic images from manipulated ones across different decision thresholds.

For pixel-level localization, the benchmark supports several complementary metrics: pixel-level F1-score and AUROC are considered the primary metrics, while Intersection over Union (IoU) is also employed in selected experiments. These metrics capture different aspects of localization performance. F1-score and IoU measure the agreement between predicted and ground-truth manipulated regions, and pixel-level AUROC assesses the ability to distinguish manipulated pixels from authentic ones across different decision thresholds.

Together, image-level and pixel-level evaluations provide a comprehensive assessment of forensic methods, accounting for both the detection of generative manipulations and their precise spatial localization. The combination of the Past Period and Next Period settings further allows the benchmark to assess the retention of previously acquired forensic capabilities and the ability to generalize to newly introduced inpainting and image-editing models.

\section{Experimental Evaluation}\label{sec:ExperimentalEvaluation}

We evaluated five publicly available image manipulation localization checkpoints on the proposed test partition using the benchmark evaluation pipeline. This comparison assesses the ability of the original checkpoints to localize generative manipulations without fine-tuning on the proposed dataset.

For MVSS-Net~\cite{chen2021mvssnet}, we evaluated two checkpoints trained on different manipulation datasets: one on CASIAv2~\cite{dong2013casia}, which contains splicing and copy-move manipulations, and the other on DEFACTO-84k~\cite{mahfoudi2019defacto}, a training subset of DEFACTO containing various types of conventional image manipulations. The publicly available SparseViT checkpoint~\cite{su2025sparsevit} was trained for manipulation localization using the joint training set defined by the CAT-Net protocol. Mesorch adopts the same training protocol as SparseViT and initializes its transformer branch with ImageNet-pretrained MiT-B3 weights. We evaluated both the full Mesorch model and its pruned variant, Mesorch-P~\cite{zhu2025mesorch}.

The evaluated checkpoints exhibited limited generalization to the generative manipulations included in the benchmark (Table~\ref{tab:pretrained-localization}). Pixel-level AUROC ranged from 0.487 to 0.530, indicating performance close to near-chance discrimination across the five checkpoints. SparseViT achieved the highest AUROC (0.530). MVSS-Net trained on CASIAv2 achieved the highest F1-score (0.083) and IoU (0.043).

\begin{table}[h]
    \centering
    \caption{Pixel-level localization performance on the proposed test partition using publicly available checkpoints. Bold and underlined values indicate the highest and second-highest scores in each column, respectively.}
    \label{tab:pretrained-localization}
    \small
    \setlength{\tabcolsep}{4pt}
    \begin{tabular}{lrrr}
        \toprule
        Checkpoint & F1 & AUROC & IoU \\
        \midrule
        MVSS-Net (CASIAv2)~\cite{chen2021mvssnet}       & \textbf{0.083} & \underline{0.524} & \textbf{0.043} \\
        MVSS-Net (DEFACTO-84k)~\cite{chen2021mvssnet}     & 0.008 & 0.487 & 0.004 \\
        SparseViT~\cite{su2025sparsevit}                 & \underline{0.061} & \textbf{0.530} & \underline{0.032} \\
        Mesorch~\cite{zhu2025mesorch}                    & 0.058 & 0.523 & 0.030 \\
        Mesorch-P~\cite{zhu2025mesorch}                  & 0.043 & 0.513 & 0.022 \\
        \bottomrule
    \end{tabular}
\end{table}

\subsection{Fine-Tuning on the Proposed Benchmark}

We fine-tuned the five model configurations for eight epochs at each of the six temporal windows defined in Section~\ref{sec:DatasetAndBenchmark}. At each stage $k$, the training set included samples from windows $w_0,\ldots,w_k$, corresponding to the generators included in the Past Period at that window. By the final stage, the training set included samples from all six generators.

At the first stage, each configuration was initialized using the same publicly available checkpoint evaluated in Table~\ref{tab:pretrained-localization}. At each subsequent stage, the model was initialized with the weights obtained at the end of the preceding stage. We used the AdamW optimizer with a cosine annealing learning-rate schedule, reinitializing both the optimizer and the scheduler at the beginning of each stage. Training used 16-bit mixed precision and an effective batch size of 64. The segmentation objective combined binary cross-entropy and Dice losses as $\mathcal{L} = 0.3,\mathcal{L}{\mathrm{BCE}} + 0.7,\mathcal{L}{\mathrm{Dice}}$.

We used the augmentation pipeline in Table~\ref{tab:augmentation} and set the augmentation multiplier to $a_m=4$ to expose training samples to multiple independently sampled augmentations within each epoch. After applying the pipeline, we flipped each image–mask pair horizontally with probability 0.5 and then rotated it by an angle sampled uniformly from ${0^\circ, 90^\circ, 180^\circ, 270^\circ}$. Both transformations were applied jointly to the image and its corresponding mask.

After augmentation, images were resized to $512 \times 512$ pixels before being provided as input to the models. During evaluation, the predicted probability maps were resized to match the resolution of the corresponding augmented ground-truth masks. The resized maps were then binarized using a threshold of 0.5 to compute pixel-level IoU and F1-score.

\begin{figure}[h]
    \centering
        \includegraphics[width=\linewidth]{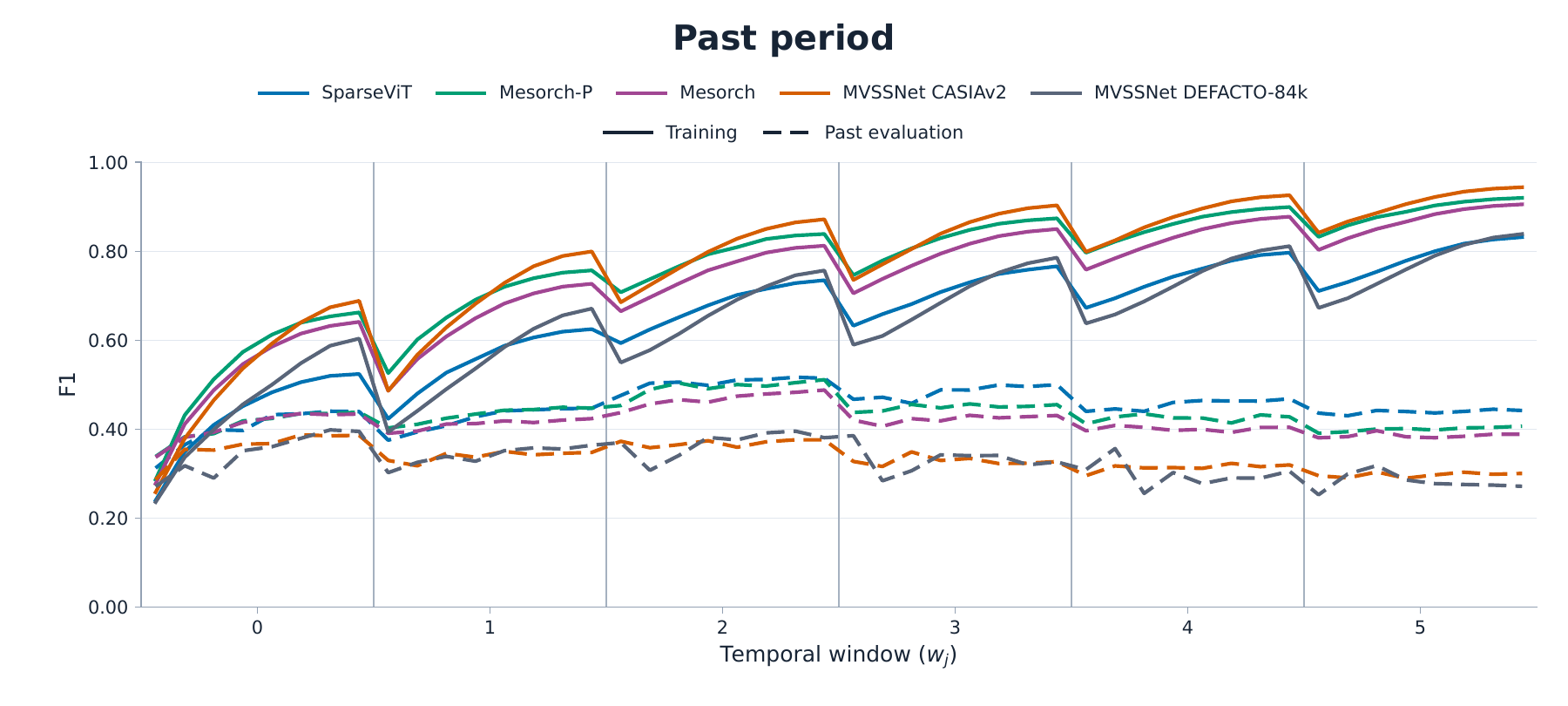}%
    \caption{Pixel-level F1-score across fine-tuning stages for training samples (solid lines) and held-out Past Period samples (dashed lines).}
    \label{fig:temporal-past}
\end{figure}

\begin{figure}[h]
    \centering
        \includegraphics[width=\linewidth]{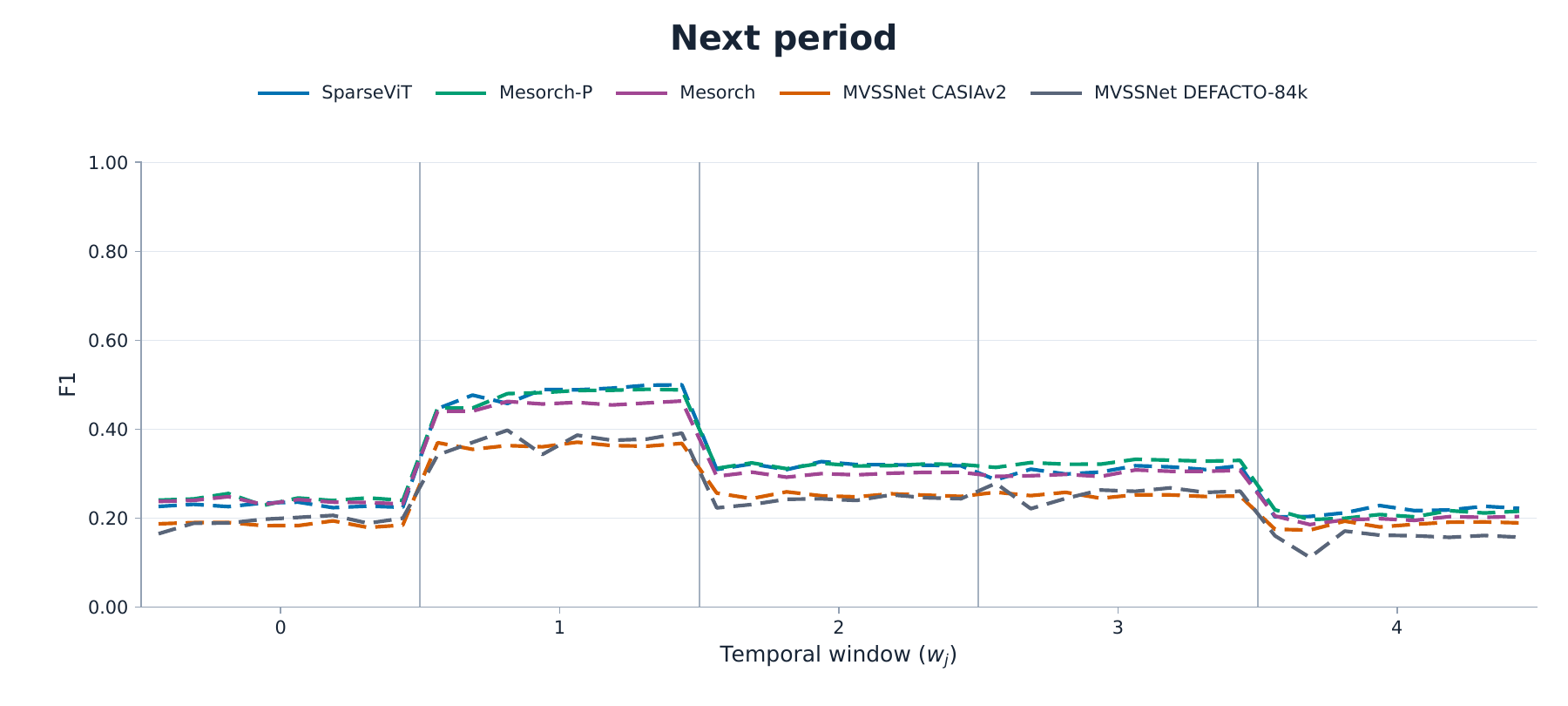}%
    \caption{Pixel-level F1-score across fine-tuning stages under the Next Period protocol. At stage $w_k$, evaluation uses the unseen generator from $w_{k+1}$.}
    \label{fig:temporal-next}
\end{figure}

\begin{figure}[h]
    \centering
        \includegraphics[width=\linewidth]{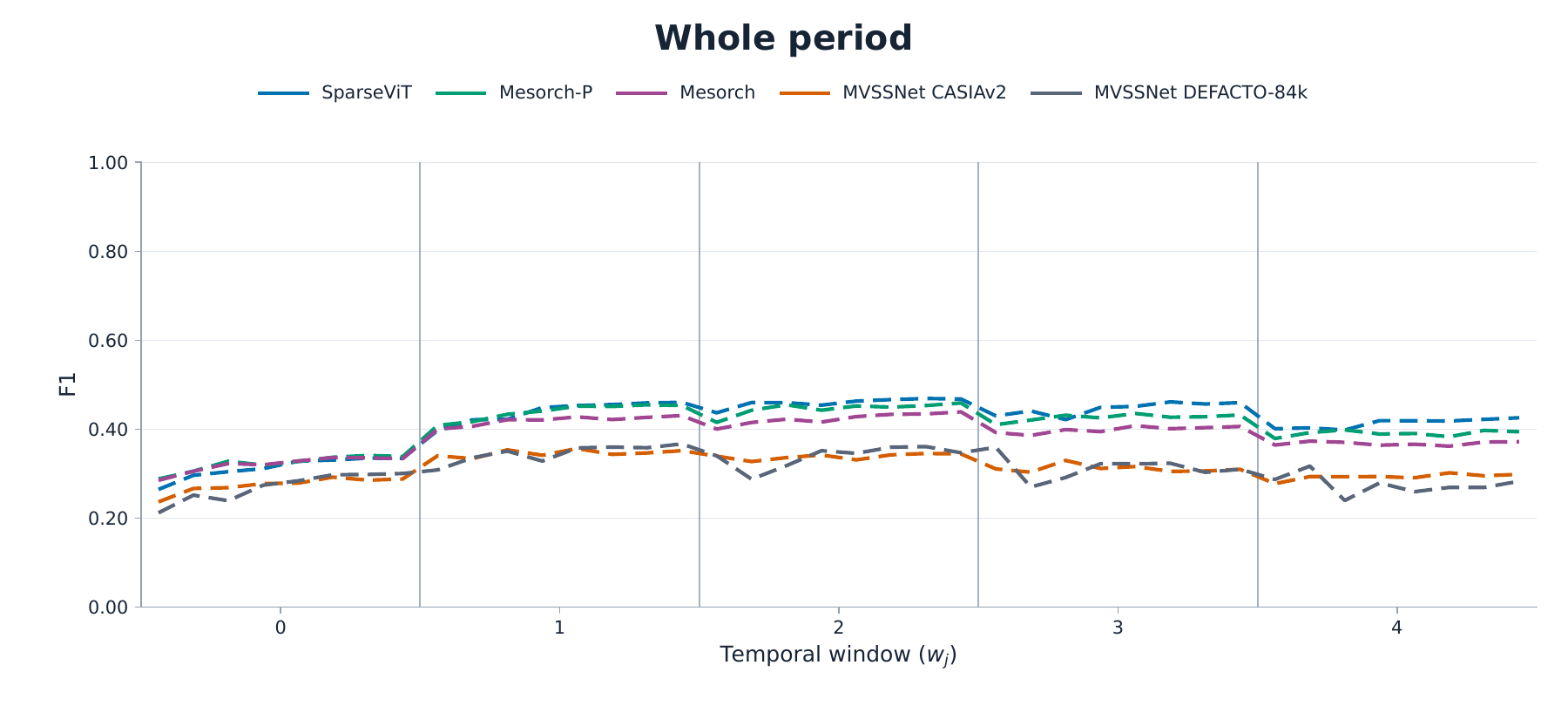}%
    \caption{Pixel-level F1-score across fine-tuning stages under the Whole Period protocol. Evaluation includes generators seen through $w_k$ and the unseen generator from $w_{k+1}$.}
    \label{fig:temporal-whole}
\end{figure}

Figures~\ref{fig:temporal-past}, \ref{fig:temporal-next}, and \ref{fig:temporal-whole} illustrate the localization performance across fine-tuning stages under the Past, Next, and Whole Period protocols, respectively.

Training F1 increased within every stage for all five configurations, with the largest within-stage gains in the first window (Figure~\ref{fig:temporal-past}). The gap between training and held-out F1 widened over fine-tuning. At the end of $w_5$, training F1 ranged from 0.83 to 0.94 and held-out Past Period F1 ranged from 0.27 to 0.44. MVSS-Net (CASIAv2) attained the highest training F1, while SparseViT led on the held-out set. The Past Period test set gains a generator at each stage, so changes in its aggregate F1 reflect both model updates and changes in the generator mix.

In the Next Period (Figure~\ref{fig:temporal-next}), all five configurations attained their highest end-of-stage F1 on FLUX.1 Kontext Dev ($w_2$), with scores ranging from 0.37 to 0.50 after training on SDXL Inpainting and FLUX.1 Fill Dev. Scores were lower on Qwen-Image-Edit-2509 and LongCat-Image-Edit, and ranged from 0.16 to 0.22 on FLUX.2 Klein 9B after training through $w_4$. The Whole Period curves varied less across stages. For example, when test samples from seen and unseen generators were combined, SparseViT's end-of-stage F1 ranged from 0.43 to 0.47 from $w_1$ through $w_4$ (Figure~\ref{fig:temporal-whole}).

Table~\ref{tab:finetuned-localization} compares the five configurations after fine-tuning through the sixth temporal window, when the Past Period includes all six generators. To assess the effect of fine-tuning, we used the same test partition, evaluation pipeline, and pixel-level metrics adopted for the original checkpoints in Table~\ref{tab:pretrained-localization}.

\begin{figure}[tbp]
    \centering
    \includegraphics[width=\textwidth]{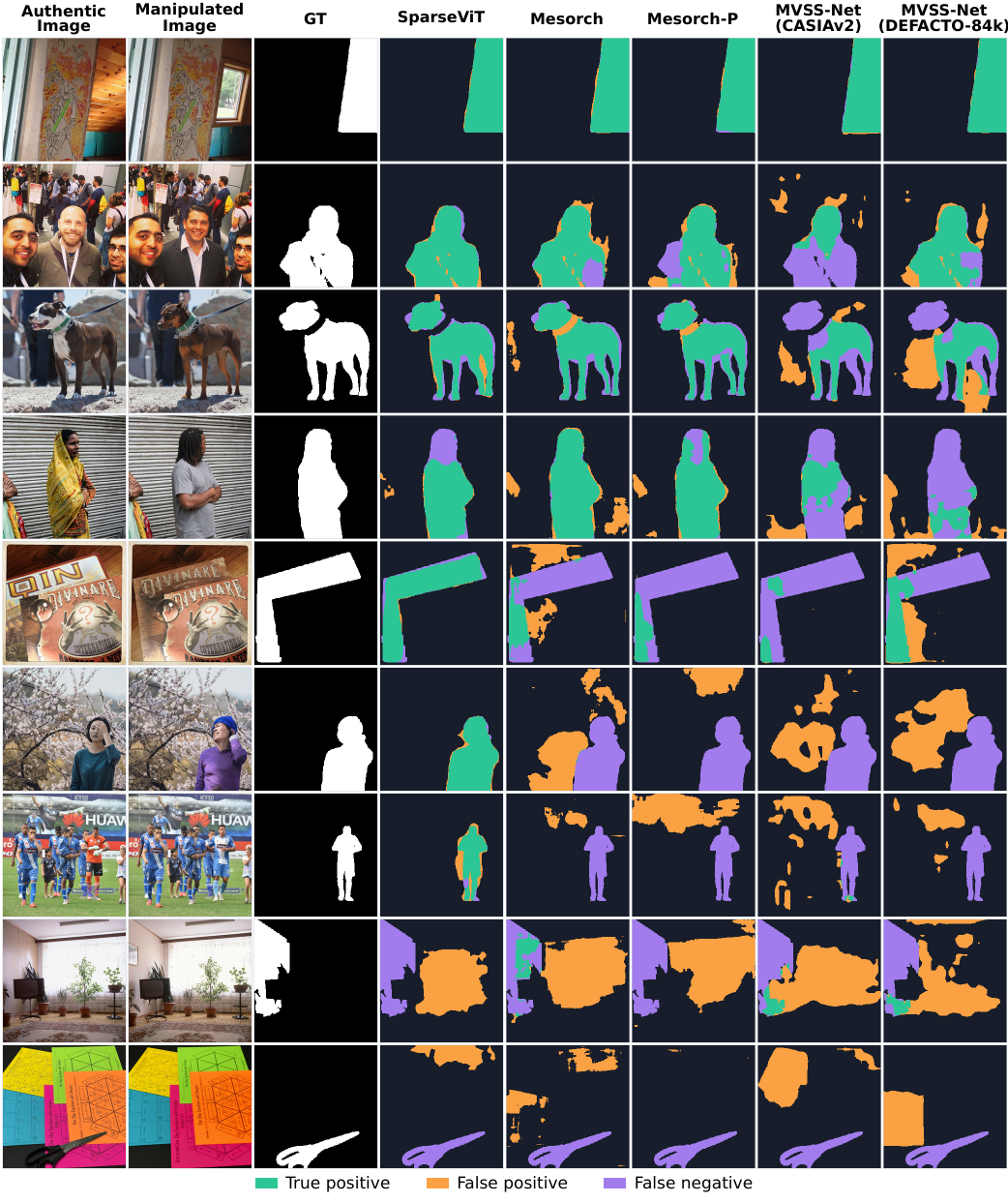}
    \caption{Qualitative comparison of pixel-level manipulation localization after fine-tuning through the sixth temporal window. Each row corresponds to a different test sample. From left to right, the columns show the authentic image, the manipulated image, the ground-truth (GT) mask, and the localization results obtained with SparseViT, Mesorch, Mesorch-P, MVSS-Net (CASIAv2), and MVSS-Net (DEFACTO-84k).}
    \label{fig:qualitative-localization}
\end{figure}

\begin{table}[h]
    \centering
    \caption{Pixel-level localization on the proposed test partition after cumulative training through the sixth window on Past Period.}
    \label{tab:finetuned-localization}
    \small
    \setlength{\tabcolsep}{4pt}
    \begin{tabular}{lrrr}
        \toprule
        Checkpoint & F1 & AUROC & IoU \\ 
        \midrule
        MVSS-Net (CASIAv2)~\cite{chen2021mvssnet}     & 0.301 & 0.762 & 0.177 \\
        MVSS-Net (DEFACTO-84k)~\cite{chen2021mvssnet} & 0.272 & 0.763 & 0.157 \\
        SparseViT~\cite{su2025sparsevit}              & \textbf{0.442} & \textbf{0.843} & \textbf{0.284}\\
        Mesorch~\cite{zhu2025mesorch}                 & 0.389 & \underline{0.833} & 0.246 \\
        Mesorch-P~\cite{zhu2025mesorch}               & \underline{0.407} & 0.820 & \underline{0.255} \\
        \bottomrule
    \end{tabular}
\end{table}

All five configurations improved across F1-score, AUROC, and IoU after fine-tuning (Tables~\ref{tab:pretrained-localization} and~\ref{tab:finetuned-localization}). SparseViT showed the largest absolute gains, increasing F1-score by 0.381, pixel-level AUROC by 0.313, and IoU by 0.252. Both Mesorch variants outperformed the two MVSS-Net configurations in terms of F1-score and IoU, while SparseViT achieved the highest scores across all three evaluation metrics. Based on its superior performance across all three evaluation metrics, SparseViT was selected for the subsequent experiments.

Figure~\ref{fig:qualitative-localization} complements the quantitative evaluation by presenting qualitative localization results for the five fine-tuned configurations. In the sixth and seventh rows, SparseViT captures most of the annotated region on the person, while the other configurations miss substantial parts of it. In the penultimate row, all five configurations produce substantial false positives outside the annotated region.

\subsection{In-domain and Cross-dataset Evaluation}

We use the proposed test set as an in-domain reference to assess the generalization ability of the fine-tuned SparseViT checkpoint across external inpainting datasets. Table~\ref{tab:ours-sparsevit-cross-dataset} summarizes the pixel-level F1-score, AUROC, and IoU obtained on the corresponding test sets that each include both manipulated and authentic images. For each external dataset, we also compared our results with those reported for publicly available localization checkpoints in the original studies, considering their corresponding manipulation subsets, preprocessing and evaluation metrics.

\begin{table}[h]
    \centering
    \caption{Pixel-level localization performance of SparseViT trained on the proposed dataset and evaluated on the proposed test set and four external benchmarks. For BR-Gen, we report the mean and standard deviation across three different evaluation runs.}
    \label{tab:ours-sparsevit-cross-dataset}
    \small
    \begin{tabular}{llll}
        \toprule
        Evaluation dataset & F1 & AUROC & IoU \\
        \midrule
        Proposed benchmark                  & 0.442 & 0.843 & 0.284 \\
        TGIF~\cite{mareen2024tgif}          & 0.233 & 0.691 & 0.132 \\
        TGIF2~\cite{mareen2026tgif2}        & 0.332 & 0.777 & 0.199 \\
        SAGI-D~\cite{giakoumoglou2025sagi}  & 0.229 & 0.674 & 0.129 \\
        BR-Gen~\cite{cai2025brgen} & $0.254 \pm 0.002$ & $0.558 \pm 0.004$ & $0.146 \pm 0.001$ \\
        \bottomrule
    \end{tabular}
\end{table}

The in-domain results provide a reference for assessing how localization performance changes when the source images, inpainting pipelines, and mask characteristics differ from those encountered during training.

\paragraph{TGIF.}
TGIF consists of text-guided object replacements applied to MS-COCO images using segmentation masks and bounding boxes~\cite{mareen2024tgif}.
The dataset is composed of both fully regenerated (FR), in which the inpainting process may also slightly modify regions outside the annotated edit, and spliced (SP) images, in which the generated region is composited into the original image. Furthermore, TGIF considers manipulations based on both semantic masks and bounding boxes. The comparison in Table~\ref{tab:tgif-f1-by-generator} uses manipulated test images from four subsets and three models: Stable Diffusion 2 (SD2), Stable Diffusion XL (SDXL) and Adobe Firefly in Photoshop (PS). SD2-SP and PS-SP contain spliced images, while SD2-FR and SDXL-FR contain fully regenerated images. We report pixel-level F1-score against the published results for uncompressed images.

\begin{table}[h]
    \centering
    \caption{Pixel-level F1-score on TGIF by generator and manipulation type. Published scores are from the uncompressed setting in Table~I of~\cite{mareen2024tgif}.}
    \label{tab:tgif-f1-by-generator}
    \small
    \begin{tabular}{lrrrr}
        \toprule
        Method & SD2-SP & PS-SP & SD2-FR & SDXL-FR \\
        \midrule
        PSCC-Net~\cite{liu2022pscc}               & 0.15                & 0.38              & 0.05              & 0.05 \\
        ImageForensicsOSN~\cite{wu2022osn}     & 0.23                & 0.36              & \textbf{0.20}     & \underline{0.18} \\
        MVSS-Net++~\cite{dong2023mvssnet}             & 0.07                & 0.08              & 0.06              & 0.09 \\
        ManTraNet~\cite{wu2019mantranet}             & 0.15                & 0.56              & 0.03              & 0.05 \\
        CAT-Net~\cite{kwon2022learning}               & \textbf{0.87}       & \textbf{0.85}     & 0.04              & 0.03 \\
        TruFor~\cite{guillaro2023Trufor}                & \underline{0.83}    & \underline{0.79}  & \underline{0.19}  & \underline{0.18} \\
        MMFusion~\cite{triaridis2024exploring}              & 0.75                & 0.74              & 0.15              & \underline{0.18} \\
        \midrule
        SparseViT (ours)      & 0.25                & 0.24              & \textbf{0.20}     & \textbf{0.27} \\
        \bottomrule
    \end{tabular}
\end{table}

On fully regenerated images, SparseViT tied ImageForensicsOSN on SD2-FR (0.20) and achieved the highest F1 on SDXL-FR (0.27), compared with 0.18 for the strongest published baselines. The SDXL-FR result demonstrates cross-dataset transfer for a generator included in our training data. On spliced images, CAT-Net ranked first on both SD2-SP and PS-SP, followed by TruFor. SparseViT obtained F1-scores of 0.25 on SD2-SP and 0.20 on SD2-FR, suggesting that its stronger relative performance on FR images also reflects the different behavior of the published baselines across manipulation types.

\paragraph{TGIF2.}
TGIF2 extends TGIF with FLUX.1 variants and random masks~\cite{mareen2026tgif2}. We evaluate the semantic-mask test subsets of FLUX.1 Schnell, Dev, and Fill Dev, which include segmentation masks and bounding boxes. Table~\ref{tab:tgif2-f1} reports mean per-image F1 at a pixel threshold of 0.5, separately for spliced (SP) and fully regenerated (FR) images. The comparison uses the corresponding \textit{Sem} results for the original checkpoints from Tables~3 and~4 of~\cite{mareen2026tgif2}.

\begin{table}[h]
    \centering
    \caption{Mean per image F1 on TGIF2 semantic-mask test images for each FLUX.1 variant. SP denotes spliced images and FR denotes fully regenerated images. Published results use the corresponding \textit{Sem} columns for original checkpoints in Tables~3 and~4 of~\cite{mareen2026tgif2}. Bold indicates the highest score in each column.}
    \label{tab:tgif2-f1}
    \small
    \setlength{\tabcolsep}{4pt}
    \begin{tabular}{@{}lrrrrrr@{}}
        \toprule
        & \multicolumn{2}{c}{Schnell} & \multicolumn{2}{c}{Dev} & \multicolumn{2}{c}{Fill Dev} \\
        \cmidrule(lr){2-3}\cmidrule(lr){4-5}\cmidrule(lr){6-7}
        Method & SP & FR & SP & FR & SP & FR \\
        \midrule
        PSCC-Net~\cite{liu2022pscc}                 & 0.03 & 0.02 & 0.02 & 0.02 & 0.08 & 0.03 \\
        ImageForensicsOSN~\cite{wu2022osn}          & 0.31 & 0.30 & 0.23 & 0.23 & 0.12 & 0.09 \\
        MVSS-Net++~\cite{dong2023mvssnet}           & 0.15 & 0.15 & 0.11 & 0.12 & 0.09 & 0.07 \\
        ManTraNet~\cite{wu2019mantranet}            & 0.06 & 0.05 & 0.04 & 0.04 & 0.06 & 0.02 \\
        CAT-Net~\cite{kwon2022learning}             & \textbf{0.88} & 0.05 & \textbf{0.87} & 0.04 & \textbf{0.86} & 0.03 \\
        TruFor~\cite{guillaro2023Trufor}            & 0.79 & 0.33 & 0.73 & 0.25 & 0.74 & 0.16 \\
        MMFusion~\cite{triaridis2024exploring}      & 0.70 & \textbf{0.34} & 0.59 & 0.20 & 0.63 & 0.12 \\
        \midrule
        SparseViT (ours)                            & 0.20 & 0.21 & 0.27 & \textbf{0.27} & 0.24 & \textbf{0.26} \\
        \bottomrule
    \end{tabular}
\end{table}

On FR images, SparseViT scored 0.27 on FLUX.1 Dev and 0.26 on Fill Dev, compared with 0.25 and 0.16 for TruFor, the strongest published original checkpoint on those variants. On Schnell, SparseViT scored 0.21 and MMFusion led with 0.34. The Fill Dev result measures cross-dataset transfer for a generator represented in our training data. On SP images, CAT-Net led on all three variants with F1-scores of 0.88, 0.87, and 0.86, compared with 0.20, 0.27, and 0.24 for SparseViT, respectively.

\paragraph{SAGI-D.}
SAGI-D employs context-aware prompts and filters generated candidates according to semantic consistency and visual plausibility~\cite{giakoumoglou2025sagi}. It also includes object removal and sequential manipulations involving multiple objects, extending the evaluation beyond the single target region considered in each manipulation of our dataset. Table~\ref{tab:sagid-iou-auroc} compares IoU and pixel-level AUROC separately for manipulated SP and FR images, using the published results for the original checkpoints.

\begin{table}[tbp]
    \centering
    \caption{Pixel-level IoU and AUROC on the spliced (SP) and fully regenerated (FR) subsets of SAGI-D. Published scores are from the original-checkpoint results in Table~5 of~\cite{giakoumoglou2025sagi} and Table~5 of its supplementary material, respectively.}
    \label{tab:sagid-iou-auroc}
    \small
    \begin{tabular}{lrrrr}
        \toprule
                           & \multicolumn{2}{c}{SP} & \multicolumn{2}{c}{FR} \\
        \cmidrule(lr){2-3}\cmidrule(lr){4-5}
        Method             & IoU   & AUROC & IoU   & AUROC \\
        \midrule
        CAT-Net~\cite{kwon2022learning}             & \underline{0.414}  & 0.699             & 0.059             & 0.587 \\
        PSCC-Net~\cite{liu2022pscc}           & 0.201              & 0.648             & 0.092             & 0.527 \\
        MMFusion~\cite{triaridis2024exploring}           & \textbf{0.463}     & \textbf{0.849}    & 0.169             & \underline{0.705} \\
        TruFor~\cite{guillaro2023Trufor}             & 0.400              & \underline{0.811} & \underline{0.196} & \textbf{0.741} \\
        \midrule
        SparseViT (ours)   & 0.194 & 0.680 & \textbf{0.200} & 0.650 \\
        \bottomrule
    \end{tabular}
\end{table}

SparseViT achieved the highest IoU on the FR subset (0.200), slightly outperforming TruFor (0.196). However, TruFor obtained a higher pixel-level AUROC (0.741 versus 0.650), indicating stronger pixel discrimination across decision thresholds despite the similar region-overlap scores at the reported operating points. On the SP subset, MMFusion achieved the highest performance according to both metrics.

\paragraph{BR-Gen.}
BR-Gen includes manipulations affecting large scene regions, such as skies and backgrounds, alongside edits involving objects and other semantic regions~\cite{cai2025brgen}. It combines LaMa and MAT with diffusion-based inpainting methods such as SDXL, whereas our dataset focuses on object-level masks within predefined area intervals. Table~\ref{tab:brgen-iou} reports IoU scores from the published cross-domain evaluation, since the BR-Gen study provides F1-score and AUROC only at the image level. Although the BR-Gen paper specifies the dataset split proportions, it does not provide the exact list of images used to obtain the published cross-domain results. We therefore constructed three non-overlapping test sets, each containing 15,000 manipulated and 1,500 authentic images, matching the reported evaluation-set size and class composition.

\begin{table}[h]
    \centering
    \caption{Pixel-level IoU on BR-Gen for methods evaluated without
    BR-Gen training. Published scores are from the cross-domain
    evaluation in Table~2 of~\cite{cai2025brgen}. For our checkpoint,
    we report the mean and standard deviation across three
    evaluation runs with different sample sets.}
    \label{tab:brgen-iou}
    \small
    \begin{tabular}{lr}
        \toprule
        Method & IoU \\
        \midrule
        ManTraNet~\cite{wu2019mantranet}                       & 0.008 \\
        MVSS-Net~\cite{dong2023mvssnet}                       & 0.029 \\
        PSCC-Net~\cite{liu2022pscc}                        & \underline{0.052} \\
        TruFor~\cite{guillaro2023Trufor}                          & 0.048 \\
        SparseViT~\cite{su2025sparsevit} & 0.049 \\
        \midrule
        SparseViT (ours)                & \textbf{0.146} $\boldsymbol{\pm}$ \textbf{0.001} \\
        \bottomrule
    \end{tabular}
\end{table}

Across the three BR-Gen evaluations, SparseViT achieved a mean IoU of 0.146 with a sample standard deviation of 0.001.  This result exceeds the published cross-domain scores obtained by the original SparseViT checkpoint (0.049) and PSCC-Net (0.052). However, BR-Gen also produced the lowest aggregate pixel-level AUROC among our external evaluations (0.558 in Table~\ref{tab:ours-sparsevit-cross-dataset}). The higher IoU may be partly attributable to the presence of SDXL-generated images in both our training data and BR-Gen. These findings indicate improved region overlap relative to the published IoU references, while highlighting limited pixel-level discrimination across decision thresholds in our evaluation.

\paragraph{Cross-dataset observations.} Across datasets, SparseViT was competitive on several fully regenerated subsets, with performance varying by generator. The strongest published baselines retained an advantage on spliced images, including all three FLUX.1 variants on TGIF2. These findings highlight the importance of evaluating the two manipulation types separately.

Nevertheless, the in-domain performance remained higher than the results obtained on all four external datasets across all three metrics. The SAGI-D results further demonstrate that rankings based on region overlap do not necessarily coincide with those based on threshold-independent pixel discrimination. Differences in generator coverage, mask characteristics, training histories, sample composition, and preprocessing should therefore be considered when interpreting these comparisons.

By focusing on manipulated images, the published subset-level comparisons on TGIF, TGIF2, and SAGI-D characterize how well methods localize an existing edit, accounting for false-positive predictions outside the annotated region. In practice, forensic methods also assess entirely authentic images, where any region flagged as manipulated constitutes a false alarm. Reporting false alarms on authentic images alongside localization scores on manipulated images would therefore give a fuller picture of performance in practical settings.

\subsection{Robustness to Image Degradations}

We evaluated the fine-tuned SparseViT checkpoint on the proposed test partition under different input transformations. We first compared performance without evaluation-time augmentation against that obtained using the full evaluation pipeline
described in Table~\ref{tab:augmentation}. We then assessed the impact of individual transformations, including JPEG compression, grayscale conversion, and Gaussian noise from the benchmark pipeline, as well as additional degradations such as WebP compression, Gaussian blur, and ISO noise. As in our training and evaluation augmentation pipelines, we chose parameter ranges for the main ablations that produce mild degradations, aiming to approximate those encountered in images shared on social media.

\begin{table}[b]
    \centering
    \caption{Pixel-level localization performance of SparseViT on the proposed test set under different evaluation transformations. The same checkpoint was used in all conditions.}
    \label{tab:sparsevit-robustness}
    \small
    \begin{tabular}{lrrr}
        \toprule
        Evaluation condition & F1 & AUROC & IoU \\
        \midrule
        Without evaluation augmentation & 0.497 & 0.875 & 0.331 \\
        Full evaluation pipeline       & 0.442 & 0.843 & 0.284 \\
        \midrule
        \multicolumn{4}{l}{\textit{Individual pipeline transformations}} \\
        JPEG (quality: 80)              & 0.477 & 0.863 & 0.313 \\
        JPEG (quality: 60)              & 0.458 & 0.849 & 0.297 \\
        Grayscale                      & 0.464 & 0.859 & 0.302 \\
        Gaussian noise (mean: 0; std: [0.015,0.075])                & 0.389 & 0.794 & 0.242 \\
        \midrule
        \multicolumn{4}{l}{\textit{Unseen transformations}} \\
        WebP (quality: 80)              & 0.438 & 0.841 & 0.280 \\
        WebP (quality: 60)              & 0.407 & 0.819 & 0.256 \\
        Gaussian blur (blur limit: [3,7]; kernel std: [0.2,0.6])                 & 0.494 & 0.874 & 0.328 \\
        ISO noise (color shift: [0.005, 0.015]; intensity [0.05,0.15])                      & 0.482 & 0.863 & 0.317 \\
        \bottomrule
    \end{tabular}
\end{table}

The full evaluation pipeline reduced the F1-score by 0.055 and IoU by 0.047 compared with evaluation without augmentation (Table~\ref{tab:sparsevit-robustness}). Pixel-level AUROC also decreased from 0.875 to 0.843, indicating reduced discrimination between manipulated and authentic pixels. These results reflect the combined effect of the transformations included in the benchmark pipeline. For both compression formats, reducing the quality setting from 80 to 60 decreased all three metrics. Specifically, the F1-score dropped by 0.019 for JPEG and 0.031 for WebP, with WebP consistently yielding lower scores at both quality settings. Gaussian blur had a negligible impact on localization performance, while ISO noise caused a smaller degradation than grayscale conversion across all three metrics. After grayscale conversion, SparseViT retained an F1-score of 0.464, suggesting that intensity information alone can still support manipulation localization. 

Among the individual transformations considered, Gaussian noise caused the largest performance degradation, reducing the F1-score and pixel-level AUROC by 0.108 and 0.081, respectively, compared with the unaugmented reference. The decrease in  AUROC indicates that Gaussian noise affects not only region overlap at the selected decision threshold but also the model's ability to discriminate manipulated pixels from authentic ones across different thresholds.

\section{Conclusion and Future Work}\label{sec:FutureWork}

We introduced InpaintTrace, a benchmark for the localization of object-level generative image manipulations. The benchmark comprises 24,000 manipulated images produced by six inpainting and image-editing models, starting from real-world images and automatically extracted object-level masks. Semantic balancing and controlled mask-area distributions promote the diversity of manipulation scenarios, while a temporal evaluation protocol organized by generator release date enables the assessment of localization performance on both previously encountered and unseen generative models.

The experimental results highlight the challenges posed by generative inpainting to existing localization methods. On the proposed test set, five publicly available checkpoints achieved pixel-level AUROC values between 0.487 and 0.530, indicating limited generalization without adaptation. Fine-tuning on the proposed benchmark substantially improved localization performance, with SparseViT increasing its in-domain F1-score from 0.061 to 0.442 and pixel-level AUROC from 0.530 to 0.843. Cross-dataset evaluations on four external benchmarks showed that relative performance varied by generator and manipulation type. On TGIF2, SparseViT exceeded the corresponding published original-checkpoint scores on fully regenerated FLUX.1 Dev and Fill Dev images. The strongest published baselines scored higher on fully regenerated Schnell and on all three spliced subsets. Robustness experiments also revealed that Gaussian noise caused the largest performance degradation among the individual transformations tested.

The cross-dataset experiments also highlighted limitations in generalization across manipulation types. Although the benchmark currently focuses on FR images, the fine-tuned model showed lower localization performance than several published methods on spliced images, where the generated region is composited into the original image. Future work will therefore extend the benchmark to include SP manipulations, enabling a more comprehensive evaluation across both manipulation types. We also plan to incorporate newer inpainting and image-editing models to expand the temporal evaluation framework and further investigate generalization to emerging generative technologies.

\bibliographystyle{plain}
\bibliography{easychair}

\end{document}